\documentclass{article}
\usepackage[preprint]{colm2026_conference}

\usepackage{microtype}
\usepackage{hyperref}
\usepackage{url}
\usepackage{booktabs}

\usepackage{amsmath}
\usepackage{amssymb}
\usepackage{mathtools}
\usepackage{amsthm}

\usepackage{xcolor}
\usepackage{pifont}

\newcommand{\cmark}{\textcolor{green!60!black}{\ding{51}}}
\newcommand{\xmark}{\textcolor{red!70!black}{\ding{55}}}

\usepackage{defs}
\usepackage{multirow}
\usepackage{algorithmic}
\usepackage{lipsum}
\usepackage{xcolor}
\usepackage[table]{xcolor}
\usepackage{subcaption}

\usepackage{lineno}

\definecolor{darkblue}{rgb}{0, 0, 0.5}
\hypersetup{colorlinks=true, citecolor=darkblue, linkcolor=darkblue, urlcolor=darkblue}

\title{ReaDMi: Task-Aware Optimization of Reasoning Data Mixtures for Large Language Model Post-Training}

\author{
\textbf{Gautam Singh}, \textbf{Kowshik Thopalli}, \textbf{Shashank Kushwaha},\\\hspace{0.35em}\textbf{James Diffenderfer} \textbf{\&} \textbf{Bhavya Kailkhura}\\\\
\hspace{0.25em}\textit{Lawrence Livermore National Laboratory}\\
\hspace{0.25em}\texttt{\{singh68, kailkhura1\}@llnl.gov}
}

\begin{document}

\ifcolmsubmission
\linenumbers
\fi

\maketitle

\begin{abstract}
Although post-training on reasoning data has become a standard approach for improving the task-solving ability of large language models, it remains unclear what constitutes the right reasoning data mixture for a given target task. Prior work on data-mixture optimization has largely focused on pretraining, while optimizing reasoning data for post-training remains underexplored. In this work, we propose \textit{ReaDMi}, a reasoning data mixture optimization approach that performs task-conditioned mixture-optimization over multiple attributes of reasoning data, such as domain and reasoning-trace length. We introduce a factorized parametrization of data mixtures that makes the multi-attribute combinatorial design space tractable. We sample a large set of candidate mixtures, conduct 200+ proxy post-training runs, fit a regressor, and perform regressor-informed search to identify the optimal mixture. Using OpenThoughts-3 as the source dataset, we find that task-aware reasoning-data mixtures improve performance over baselines on average for AIME, MATH-500, LiveCodeBench, and GPQA. We further show that mixtures discovered using proxy training runs with 7B-parameter models transfer to larger models and larger post-training datasets.
\end{abstract}

\section{Introduction}
Post-training large language models (LLMs) for reasoning can yield significant gains in their problem-solving by enabling additional test-time compute~\citep{wang2022self, wei2022chain, snell2024scaling, liu2025deepseek}. A common approach is supervised fine-tuning (SFT) on reasoning datasets, allowing LLMs to mimic human-like System-2 behaviors such as planning, proposing candidate solutions, verifying intermediate steps, and backtracking while searching for solutions to difficult problems \citep{liu2025deepseek, muennighoff2025s1, gandhi2025cognitive}. To build this capability, researchers are increasingly curating reasoning datasets such as OpenThoughts, Sky-T1, and Bespoke-Stratos~\citep{guha2025openthoughts,sky_t1_2025,bespoke_stratos_2025}.

However, a central question in reasoning-centric post-training is: how should we select the right reasoning data for post-training for a target task? Existing approaches typically rely on manually designed data recipes or heuristics about what constitutes good reasoning data \citep{guha2025openthoughts, muennighoff2025s1}. This has several limitations. Manually designed recipes can be suboptimal and often depend on expert intuition. Moreover, such heuristics may not transfer across tasks, model scales, and model families, given the complexity of the relationship between data recipes and downstream post-training performance.

Additionally, reasoning-data comes with a multiplicity of attributes associated with each reasoning trace, e.g., length, difficulty, reasoning behaviors, correctness, or reasoning-tree depth \citep{metarater, muennighoff2025s1, wang2025octothinker}. Specifying a data recipe over these attributes induces a combinatorially large design space, making manual design difficult, motivating the need for an automated procedure for optimizing reasoning-data mixtures. 
Although data-mixture optimization has been studied for LLM pretraining by leveraging proxy training setups and surrogate models to guide data mixtures for larger-scale training \citep{liu2024regmix, chen2026olmix}, comparatively little attention has been given to optimizing data mixtures for reasoning-centric post-training.

In this work, we introduce \textit{ReaDMi}, an optimization procedure to search for optimal \underline{re}asoning \underline{d}ata \underline{mi}xtures for supervised fine-tuning. Concretely, we study data-mixture optimization on top of large-scale chain-of-thought datasets, using OpenThoughts-3~\citep{guha2025openthoughts} as our training dataset. Our approach operates by first tagging each reasoning data sample with relevant attributes e.g., domain, difficulty, and CoT length. Next, we introduce a compositional parametrization of data mixtures over these multiple attributes that mitigates the combinatorial explosion of the mixture design space. We then train a swarm of 200+ 7B-parameter models on a diverse set of randomly sampled data mixtures and acquire validation performances on the target task. Next, we train a regressor on the swarm, enabling us to densely search the data mixture space to identify the optimal mixture. Finally, we show that the identified optimal mixtures remain effective when applied to fine-tuning of larger models and larger reasoning datasets.

Our contributions are as follows:
\textbf{(1)} We cast reasoning-data design for SFT as a task-conditioned mixture-optimization problem over multiple attributes (domain, difficulty, and CoT length).
\textbf{(2)} We propose a factorized compositional mixture parametrization that mitigates the combinatorial explosion of free parameters by more than 80\% in our setting.
\textbf{(3)} We build an optimization pipeline on OpenThoughts-3: sample data mixtures, run 200+ proxy post-training experiments, train a regressor, and search densely within the feasible mixture space to identify the best mixture.
\textbf{(4)} We show empirical gains on AIME, MATH-500, LCB, and GPQA, where mixtures from our framework improve average \textit{pass@1} over the baseline mixtures in a transfer setting involving reasoning fine-tuning of larger-models and with a larger-data size.

\section{Background}
\subsection{RegMix}
RegMix \citep{liu2024regmix} is a data-mixture optimization framework for language model pretraining. It uses smaller-scale proxy training runs to collect a swarm of data points that capture how mixture weights affect downstream performance. It then fits a regressor over the swarm data points and uses the regressor to search for the optimal mixtures for larger-scale training.
In this framework, we are given a training dataset $\cD_\text{train}$, a task-specific validation set $\cD_\text{val}$, and a task-specific test set $\cD_\text{test}$. Each example in the training set is tagged with a \textit{domain} attribute, i.e., the data source from which the sample originates.

\textbf{Data Mixture.} RegMix represents a data mixture with a vector $\smash{\bw \in \eR^{K}}$, where each component $w_k$ denotes the sampling proportion assigned to domain $k$. Formally, the mixture is constrained as $\smash{\bw = [w_{1}, \ldots, w_{K}],\ \text{s.t.}\ \sum_{k=1}^K w_{k} = 1}$.

\textbf{Mixture Exploration and Swarm Collection.}
RegMix leverages a Dirichlet distribution to explore the space of data mixture weights. For each sampled mixture $\smash{\bw^{(n)}}$, RegMix runs training on a smaller model and smaller dataset---known as a \textit{proxy} training run---and evaluates the resulting model on the validation set to get the target $\smash{y^{(n)}}$:
\begin{align*}
    \bw^{(n)} \sim \operatorname{Dir}(K, \alpha); && \bta^{(n)} &\leftarrow \operatorname{Train}(\bta_0, \cD_\text{train}, \texttt{mix=}\bw^{(n)}); &&
    y^{(n)} \leftarrow \operatorname{Evaluate}(\bta^{(n)}, \cD^\text{val});
\end{align*}
where $\bw^{(n)}$ denotes the $n$-th mixture sampled from the Dirichlet policy, $\alpha$ is a Dirichlet parameter controlling the centroid and sharpness of the sampled weights, $\bta_0$ denotes the untrained LLM parameters, and $\smash{\bta^{(n)}}$ denotes the trained LLM model parameters where training was done on data having a mixture $\bw^{(n)}$. Repeating this process several times yields a dataset of paired observations $\smash{\{(\bw^{(n)}, y^{(n)})\}}$, also called \textit{swarm}, that is used to fit a regressor $f$. A trained $f$ acts as a surrogate model that predicts the target $y$ from the mixture weights: $\smash{f \leftarrow \operatorname{FitRegressor}(\smash{\{(\bw^{(n)}, y^{(n)})\}}})$, where $\smash{f: \eR^{K} \rightarrow \eR}$.

\textbf{Finding the Optimal Mixture.}
Given the regressor $f$, RegMix searches for the mixture that minimizes predicted validation loss. The selected mixture $\bw^*$ is then used to run the final post-training on the LLM:
\begin{align*}
    \bw^{*} &\leftarrow \arg \min_{\bw} f(\bw); \qquad
    \bta^* \leftarrow \operatorname{Train}(\bta_0, \cD_\text{train}, \texttt{mix=}\bw^{*}).
\end{align*}
The trained LLM with parameters $\bta^*$ is expected to perform well on the target task.

\subsection{OpenThoughts}
OpenThoughts-3~\citep{guha2025openthoughts} is a dataset of 1.2M reasoning chains of thought generated by the teacher model \texttt{QwQ-32B}. It is constructed by first curating 75K high-quality problems spanning math, science, and code, and then sampling 16 chains of thought per problem. Although OpenThoughts studies how reasoning performance scales with dataset size and includes ablations that support its data design choices; it does not study how one may search for an optimal reasoning data mixture optimized for a specific target task.

\section{Method}
\label{sec:method}
In this section, we describe \textit{ReaDMi}, the reasoning data mixture optimization approach that we propose in this work. ReaDMi casts reasoning-data mixture design as a multi-attribute mixture optimization problem.

\textbf{Tagging.} We are given a large reasoning training dataset $\cD = \{\bx\}$, e.g., OpenThoughts \citep{guha2025openthoughts, bespoke_stratos_2025, muennighoff2025s1}, where each sample $\bx$ consists of a question, a CoT and a final answer. Given such a dataset $\cD$, we start by first tagging each sample, i.e., assigning $M$ discrete attribute values or tags to each sample $\bx \in \cD$:
\begin{align*}
    \bz = (z^{\text{attr}_1}, \ldots, z^{\text{attr}_M}) \leftarrow \operatorname{tagger}(\bx),
\end{align*}
where $\operatorname{tagger}(\cdot)$ denotes a tagging function. A tag $z^{\text{attr}_m}$ is a feature relevant for deciding whether to select this data sample or not. Each tag belongs to an attribute-specific vocabulary of tags $\mathcal{V}^{\text{attr}_m}$. In this work, we consider three attributes: domain, difficulty, and CoT length. The domain vocabulary contains 10 tags e.g., \textit{algebra} and \textit{geometry}. The difficulty tags are: \textit{easy}, \textit{medium}, and \textit{hard}. The CoT-length tags are: \textit{short}, \textit{medium}, and \textit{long}. The tagging procedure depends on the attribute and is described in detail in Appendix \ref{ax:tagging}.

\textbf{Dataset Design Parametrization.} Given a tagged dataset $\cD$, we parametrize its composition in terms of the distribution of data samples over all tag-tuples in $\mathcal{V}^{\text{attr}_1} \times \cdots \times \mathcal{V}^{\text{attr}_M}$. In full generality, we can associate $\cD$ with a collection of mixture weights (simply called \textit{mixture}) $\bw = (w_\bz)$, where
\begin{align*}
    w_{\bz} = \dfrac{|\{\bx \in \cD \mid \operatorname{tagger}(\bx) = \bz\}|}{|\cD|}, \qquad \bz \in \mathcal{V}^{\text{attr}_1} \times \cdots \times \mathcal{V}^{\text{attr}_M}
\end{align*}
Here, $|\cdot|$ denotes set cardinality. Each weight $w_{\bz} \in \bw$ is equal to the fraction of samples in $\cD$ having tag-tuple $\bz$. For example, if $\bz = (\texttt{algebra}, \texttt{easy}, \texttt{short})$, then $w_{\bz}$ denotes the fraction of samples in $\cD$ that belong to the algebra domain, are easy, and have short CoTs.

\textbf{Factored Mixture.} In full generality, design space of $\bw$ contains $\smash{\prod_{m=1}^M |\mathcal{V}^{\text{attr}_m}| - 1}$ free parameters, which is prohibitively large since the number of possible attribute combinations grows exponentially in number of attributes. To obtain a more tractable parametrization, we instead introduce, for each attribute $\text{attr}_m$, independent mixture weights $\smash{\bw^{\text{attr}_m} \in \mathbb{R}^{|\mathcal{V}^{\text{attr}_m}|}}$ with $\smash{\sum_{v \in \mathcal{V}^{\text{attr}_m}} \bw^{\text{attr}_m}_v = 1}$. Hence, under this parametrization, the complete data mixture is captured by the concatenation:
\begin{align*}
    \bw = \operatorname{concat}\!\left(\bw^{\text{attr}_1}, \ldots, \bw^{\text{attr}_M}\right); \qquad
    w_\bz = \dfrac{|\{\bx \in \cD \mid \operatorname{tagger}(\bx) = \bz\}|}{|\cD|} = \prod_{m=1}^M w^{\text{attr}_m}_{z^{\text{attr}_m}}.
\end{align*}
Here, $w^{\text{attr}_m}_{z^{\text{attr}_m}}$ denotes the proportion of samples having tag $z^{\text{attr}_m}$ for the $m$-th attribute. This factorization reduces the number of free parameters to $\smash{\sum_{m=1}^M |\mathcal{V}^{\text{attr}_m}| - M}$, which is much more manageable and grows linearly in the number of attributes $M$. In our setting, with 10 domains, 3 difficulty levels, and 3 length categories, the number of free parameters decreases from 89 to 13. For example, if $\bz = (\texttt{algebra}, \texttt{medium}, \texttt{short})$, then its mixture weight is given by the product of per-attribute weights: $\smash{{w_\bz = w^{\text{domain}}_{\texttt{algebra}} \, w^{\text{difficulty}}_{\texttt{medium}} \, w^{\text{length}}_{\texttt{short}}}}$.

\subsection{Optimizing the Mixture}
Next, we seek to optimize the mixture $\bw$ given a training dataset $\smash{\cD_\text{train}}$, a task-specific validation set $\smash{\cD^\text{val}}$, and a total budget $N$ on the number of samples to be used in reasoning post-training.

\textbf{Mixture Exploration.}
We use a Dirichlet distribution to explore the space of mixtures. To sample a mixture $\bw$, we first sample the per-attribute mixture weights and then concatenate them to form the full mixture vector:
\begin{align*}
    \bw^{\text{attr}_m} \sim \operatorname{Dir}(|\mathcal{V}^{\text{attr}_m}|, \alpha), \ \forall m; \qquad
    \bw = \operatorname{concat}(\bw^{\text{attr}_1}, \ldots, \bw^{\text{attr}_M}).
\end{align*}
Here, $\alpha$ is the Dirichlet hyperparameter controlling the centroid and sharpness of the sampled weights.

\textbf{Data Selection.}
Given the mixture $\bw$, we construct a post-training dataset $\smash{\cD^{\text{select}}_{\bw, N}}$ by selecting examples according to the mixture as follows:
\begin{align*}
    \cD^{\text{select}}_{\bw, N} = \bigcup_{\bz} \cD_{\bz}^{\text{train}}[1:N w_\bz];
\end{align*}
where $\smash{\cD_{\bz}^{\text{train}} \subseteq \cD^\text{train}}$
denotes the subset of training examples with tag-tuple $\bz$, and  $N w_\bz$ denotes the number of samples needed for tag-tuple $\bz$ to achieve the desired mixture $\bw$. $\smash{\cD_{\bz}^{\text{train}}[1:N w_\bz]}$ denotes taking the first $\smash{N w_\bz}$ samples from $\smash{\cD_{\bz}^{\text{train}}}$. Note that in case enough samples are not available for a tag-tuple $\bz$, the mixture $\bw$ is resampled afresh.

\textbf{Proxy Model Training and Evaluation.}
For each mixture $\smash{\bw^{(n)}}$, we construct the corresponding dataset $\smash{\cD^{\text{select}}_{\bw^{(n)}}}$, train a proxy model on it, and evaluate the resulting model on the validation set:
\begin{align*}
    \bta^{(n)} &\leftarrow \operatorname{Train}(\bta_0, \cD^{\text{select}}_{\bw^{(n)}}); \qquad
    y^{(n)} \leftarrow \operatorname{Evaluate}(\bta^{(n)}, \cD^\text{val}).
\end{align*}
Here, $\smash{\bta_0}$ denotes the base model parameters, and $\smash{\bta^{(n)}}$ denotes the post-trained model parameters. Repeating this process yields paired observations $\smash{\{(\bw^{(n)}, y^{(n)})\}}$.

\textbf{Regression.}
We use the collected mixture-performance pairs to fit a regressor $f$ that predicts validation performance from a mixture: $\smash{f \leftarrow \operatorname{FitRegressor}(\{(\bw^{(n)}, y^{(n)})\})}$, where $\smash{f : \mathbb{R}^{\sum_{m=1}^M |\mathcal{V}^{\text{attr}_m}|} \rightarrow \mathbb{R}}$.

\textbf{Mixture Search Procedure.}
Given the fitted regressor $f$, we sample $\Omega = 100$ million candidate mixtures, filter those that are attainable under the given training data, score the mixtures using $f$, and take the average of 100 best-performing mixtures as the optimal mixture $\smash{\bw^*}$ for final post-training:
\begin{align*}
    \bw^* &\leftarrow \operatorname{TopKAverage}(f, \{\bw^{(1)} \ldots, \bw^{(\Omega)}\}, \texttt{topk=}100); \qquad
    \bta^* \leftarrow \operatorname{Train}(\bta_0, \cD^{\text{select}}_{\bw^*}).
\end{align*}
The post-trained model with parameters $\smash{\bta^*}$ is then evaluated on the target task.

\section{Related Work}

\textbf{Data Mixture via Proxy Training.} An early line of works optimize domain weights via direct optimization within a proxy learning setting. DoReMi~\citep{xie2023doremi} formulates domain weighting as a group distributionally robust optimization problem, iteratively updating weights based on excess loss on the proxy. DoGE~\citep{Doge} casts reweighting as a bilevel optimization problem, estimating each domain's contribution to validation performance via the proxy.
MATES~\citep{mates2024} operates at a finer granularity, scoring individual examples using a data influence model to select the most useful data points for the current training state.

\textbf{Data Mixture via Surrogate Models.} A complementary line of work performs mixture optimization through \emph{surrogate modeling}.
RegMix~\citep{liu2024regmix, chen2026olmix, kang2024autoscale, ge2024bimix, chen2025admire, diao2025nemotron} trains proxy LLMs on sampled mixtures and fits a surrogate regression model to predict downstream performance, enabling efficient search over the full mixture space.
Data Mixing Laws~\citep{datamixinglaws2024} extend this approach by deriving scaling-law relationships between mixture composition and loss.
Meta-Rater~\citep{metarater} follows a similar regression paradigm using 25 fine-grained per-sample scoring dimensions, though applied in a general pretraining setting.
A third line avoids proxy training entirely.
DSIR~\citep{dsir} selects fine-tuning data via importance resampling to match a target distribution.
Chameleon~\citep{chameleon} computes kernel-based leverage scores over domain embeddings from a pretrained model, guiding data selection without any additional training.

\textbf{Reasoning Data Synthesis.} Reasoning data synthesis and distillation are used to turn base LLMs into reasoning-capable models \citep{guha2025openthoughts,bespoke_stratos_2025,sky_t1_2025, muennighoff2025s1}. Others have studied useful cognitive behaviors and other CoT attributes in the reasoning chain to assess its helpfulness for reasoning training \citep{gandhi2025cognitive, metarater, wang2025octothinker, guha2025openthoughts}. However, these works seek to uncover isolated heuristics about goodness of reasoning data, rather than aiming to properly optimize the reasoning data mixture for a task.

\section{Experiments}

\subsection{Setup}

\textbf{Training Dataset.} Our training dataset is OpenThoughts-3~\citep{guha2025openthoughts} containing 1.2M samples. We tag the 1.2M samples with 10 domains (algebra, arithmetic, calculus, chemistry, code contest, code reasoning, discrete mathematics, geometry, physics, and probability/statistics), 3 difficulty levels (low, medium, high), and 3 reasoning-length categories (short, medium, long). The count of samples for each of these tags is illustrated in Figure \ref{fig:ot3-tags}. We provide a detailed description of the tagging process in Appendix~\ref{ax:tagging}. 

\begin{figure}
    \centering
    \includegraphics[width=1.0\linewidth]{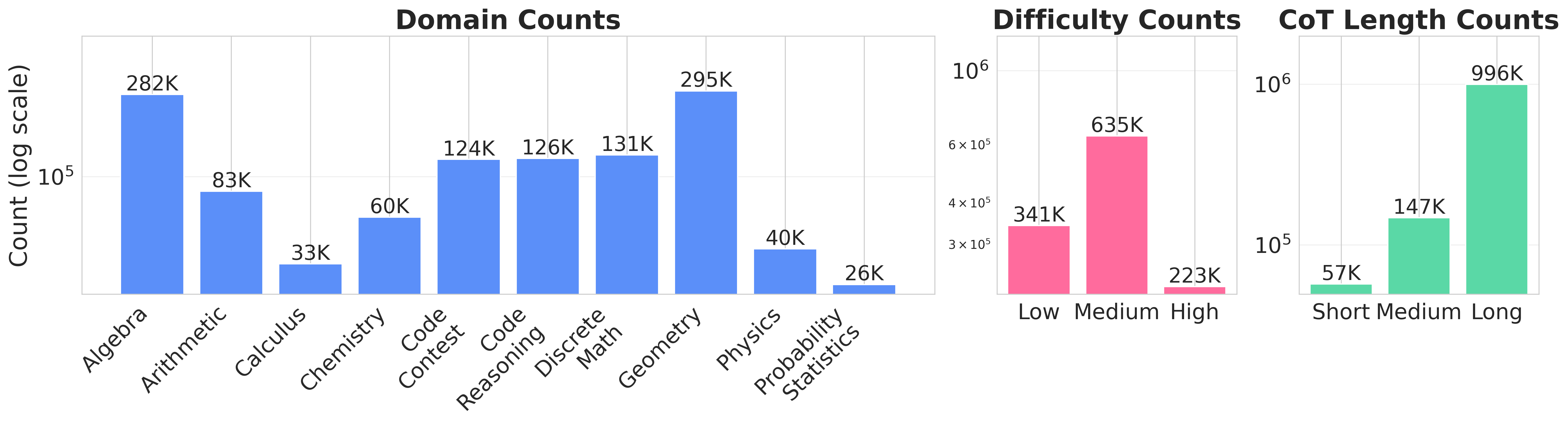}
    \caption{\textbf{Overview of OpenThoughts-3 Dataset After Tagging.} We show the marginal distribution of tags in the examples in OpenThoughts-3 across domain, difficulty, and chain-of-thought (CoT) length attributes.}
    \label{fig:ot3-tags}
\end{figure}

\textbf{Mixture Baselines.} We compare the mixtures obtained from our proposed method, ReaDMi, with three baselines. (1) \textbf{Manual} leverages a heuristic data mixture for each benchmark i.e., using samples belonging to the math domain for benchmarks (AIME, MATH500), samples belonging to the science domain for GPQA-D and samples belonging to the code domain for LCB. (2) \textbf{Chameleon} is a state-of-the-art task-agnostic approach for obtaining data mixture by only looking at the training data samples. (3) \textbf{Random} refers to data selection approach of randomly drawing the desired number of samples from OpenThoughts-3 without replacement. This also corresponds to the natural underlying data distribution or mixture of OpenThoughts-3. Unless specified, for all mixtures (including ours), we take number of selected training samples $N$ to be 20,000. For more details, see Appendix \ref{ax:mixtures}.

\textbf{Benchmarks and Metric.} We evaluate our models on four reasoning benchmarks: AIME (2024, 2025, and 2026), MATH-500, LiveCodeBench (LCB), and GPQA-D. We evaluate final performances on these benchmarks in terms of \texttt{pass@1}.

\textbf{ReaDMi Swarm.} We train \texttt{Qwen-2.5-7B} on 225 mixtures sampled using the approach described in Section \ref{sec:method}. For each of the 6 target tasks we consider in this work: AIME (2024, 2025, and 2026), MATH-500, LiveCodeBench, and GPQA-D; we associate a validation set to them as follows: (1) \textit{AIME:} We use AIME-2023 as the validation set. (2) \textit{MATH-500:} We take MATH dataset and remove the MATH-500 examples to obtain a validation set. (3) \textit{GPQA-D:} We take GPQA-Main and remove the GPQA-D examples to obtain the validation set. (4) LCB: we use LCB \texttt{v1\_v2} as the validation set. In the rest of the paper, we refer to these validation sets using their short labels AIME-Val, MATH-Val, LCB-Val, and GPQA-Val, respectively. For each trained model in the swarm and for each validation set listed above, we evaluate the validation cross-entropy loss. The cross-entropy loss is computed on the responses produced by a teacher model i.e., \texttt{QwQ-32B}---the same teacher as that used for constructing OpenThoughts-3 \citep{guha2025openthoughts}. These validation losses are used to build the swarm dataset that is used to train the regressor and later used for mixture optimization.
\begin{table}[h]
\caption{\textbf{Benchmarks and their Associated Validation Sets.} We list the benchmarks we test our models on and their corresponding validation sets that were used to train the regressors. The symbol $\setminus$ denotes set subtraction.}
\label{tab:val-short-hands}
\centering

\begin{tabular}{@{}l|c|c@{}}
\toprule
Benchmark  & Validation Set & Short Label (val) \\ \midrule
AIME-$\{2024,2025,2026\}$  & AIME-2023 & AIME-Val      \\
MATH-500 & MATH-Full $\setminus$ MATH-500 & MATH-Val \\
LCB \texttt{v4\_v5} & LCB \texttt{v1\_v2} & LCB-Val     \\
GPQA-D     & GPQA-Main $\setminus$ GPQA-D & GPQA-Val \\ \bottomrule
\end{tabular}
\end{table}

\subsection{Results}

\subsubsection{Intrinsic Evaluation of the Regressor}
In Table \ref{tab:regressor_performance}, we evaluate the regression models by measuring how well they predict validation loss given an unseen mixture as input. Specifically, for each target benchmark or task, from the available 225 mixture--loss swarm, we create 32 random 80-20 train/test splits and we report the mean and standard deviation for two metrics: Spearman rank correlation $\rho$, which measures whether the regressor preserves the ordering of candidate mixtures, and RMSE, which measures the absolute prediction error. Across all validation sets, the GBM regressor consistently outperforms the linear regressor, achieving both higher rank correlation and lower RMSE. This gap is particularly pronounced on GPQA-Val, suggesting that the relationship between mixture composition and downstream performance is nonlinear and is better captured by GBM. Based on these results, in downstream experiments, we shall use GBM as the default regressor for ranking the candidate mixtures.
\begin{table}[h]
\centering
\small
\caption{\textbf{Regressor Intrinsic Performance.} We report the intrinsic performance of a GBM regressor and a linear regressor trained to predict validation cross-entropy loss from the data mixture. Metrics are Spearman rank correlation $\rho$ and RMSE. Across all validation datasets, the GBM regressor consistently outperforms the linear regressor.}
\label{tab:regressor_performance}
\begin{tabular}{@{}l|cc|cc@{}}
\toprule
& \multicolumn{2}{c}{\textbf{GBM Regressor}} & \multicolumn{2}{|c}{\textbf{Linear Regressor}} \\
\cmidrule(lr){2-3} \cmidrule(lr){4-5}
\textbf{Dataset} & \textbf{Spearman $\rho$ $(\uparrow)$} & \textbf{RMSE $(\downarrow)$} & \textbf{Spearman $\rho$ $(\uparrow)$} & \textbf{RMSE $(\downarrow)$} \\
\midrule
MATH-Val & $0.864 \pm 0.048$ & $(1.15 \pm 0.25)\times 10^{-2}$ & $0.799 \pm 0.069$ & $(1.20 \pm 0.22)\times 10^{-2}$ \\
GPQA-Val & $0.981 \pm 0.009$ & $(4.20 \pm 0.70)\times 10^{-3}$ & $0.757 \pm 0.056$ & $(1.55 \pm 0.15)\times 10^{-2}$ \\
LCB-Val  & $0.972 \pm 0.015$ & $(8.90 \pm 1.40)\times 10^{-3}$ & $0.886 \pm 0.043$ & $(3.64 \pm 0.26)\times 10^{-2}$ \\
AIME-Val & $0.884 \pm 0.030$ & $(8.90 \pm 1.80)\times 10^{-3}$ & $0.815 \pm 0.050$ & $(1.06 \pm 0.16)\times 10^{-2}$ \\
\bottomrule
\end{tabular}
\end{table}

\begin{figure*}[t]
    \centering
    \includegraphics[width=0.99\linewidth]{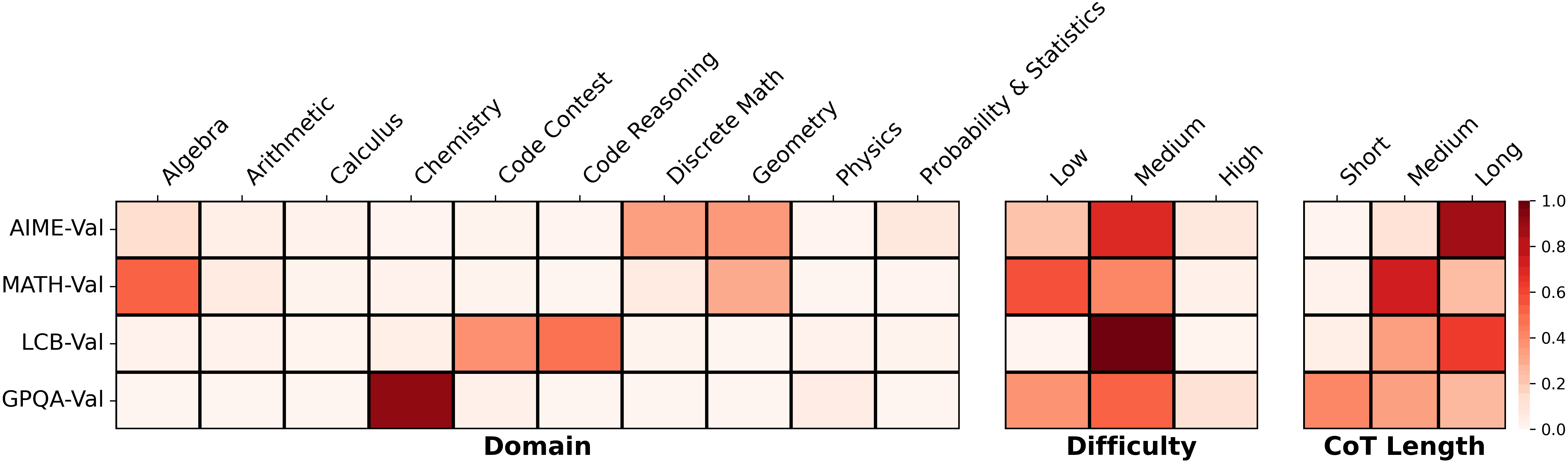}
    \caption{\textbf{Optimal Data Mixture according to the GBM Regressor.} We visualize the optimal data mixtures that minimize the validation losses predicted by the GBM regressors for the various benchmarks of interest.}
    \label{fig:gbm-optimal-mixtures}
\end{figure*}

\subsubsection{Qualitative Analysis of Optimal Mixture}

Figure \ref{fig:gbm-optimal-mixtures} visualizes the optimal mixture weights found by our approach for each benchmark validation set as a heatmap over domains, difficulty levels, and CoT lengths. Several task-specific patterns emerge. (1) For AIME-Val, the optimal mixture places high weight on discrete mathematics and geometry, together with medium difficulty and long CoT traces. (2) For MATH-Val, in contrast, the optimal mixture emphasizes algebra and geometry, with lower difficulty and medium-length CoTs. In particular, these mixtures capture the common intuition that AIME problems are generally harder than MATH-500 problems, and correspondingly assign more mass to longer reasoning chains for AIME. Furthermore, although both AIME and MATH are mathematics benchmarks, a finer-grained and non-obvious domain profile (e.g., algebra versus discrete mathematics) is captured in the learned mixing weights. (3) For LCB-Val, the optimal mixture emphasizes code contest and code reasoning data, medium difficulty, and longer CoTs. (4) Finally, for GPQA-Val, the optimal mixture places the highest mass on chemistry, favors low-to-medium difficulty, and remains relatively uniform across CoT lengths.

\subsubsection{Regressor Generalization to Larger Model and Dataset Sizes}
\begin{figure*}[t]
    \centering

    \begin{subfigure}[t]{\textwidth}
        \centering
        \begin{subfigure}[b]{0.249\textwidth}
            \includegraphics[width=\textwidth]{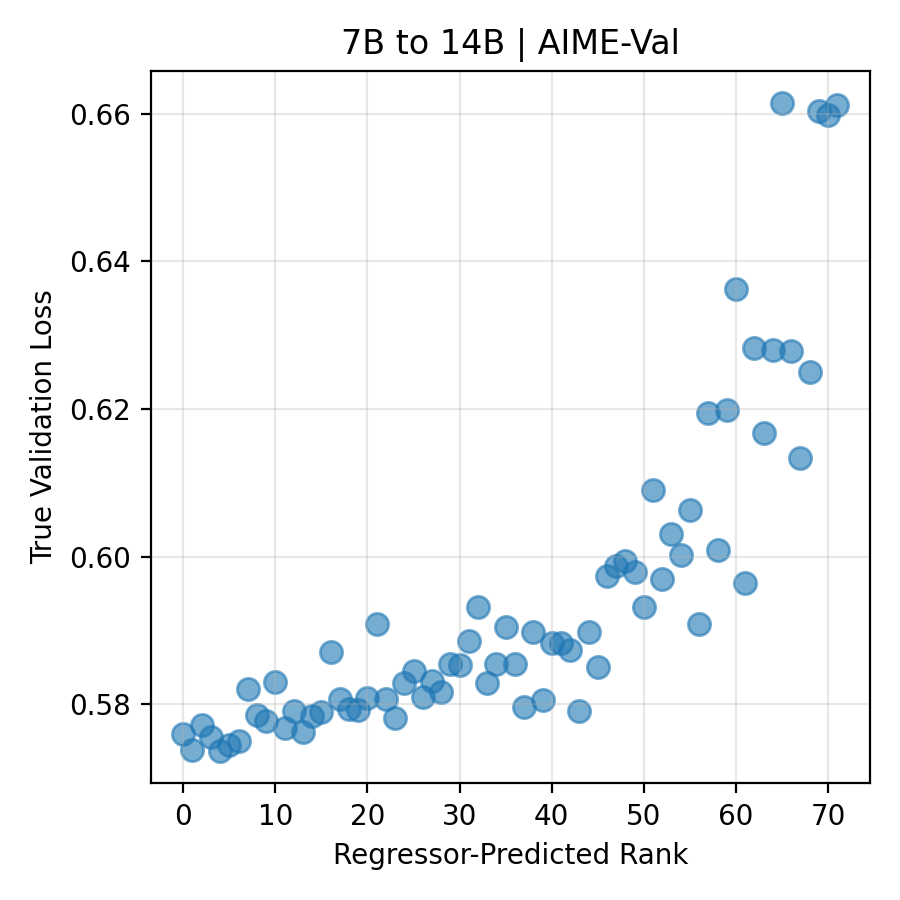}
        \end{subfigure}\hfill
        \begin{subfigure}[b]{0.249\textwidth}
            \includegraphics[width=\textwidth]{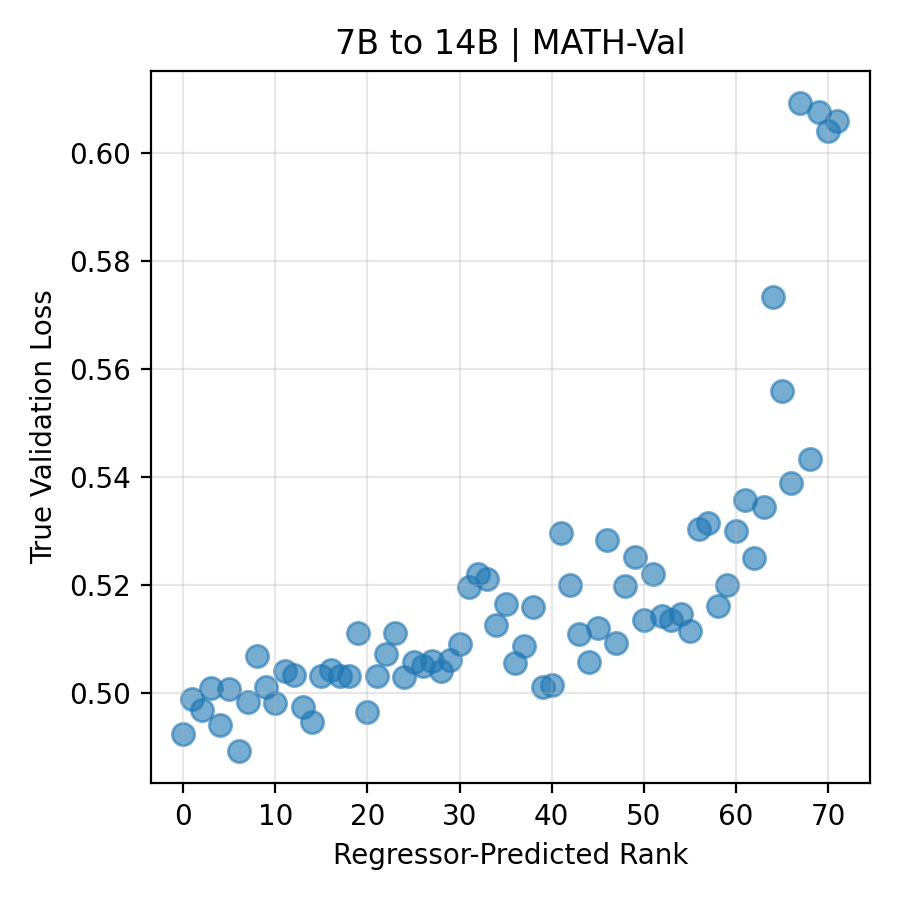}
        \end{subfigure}\hfill
        \begin{subfigure}[b]{0.249\textwidth}
            \includegraphics[width=\textwidth]{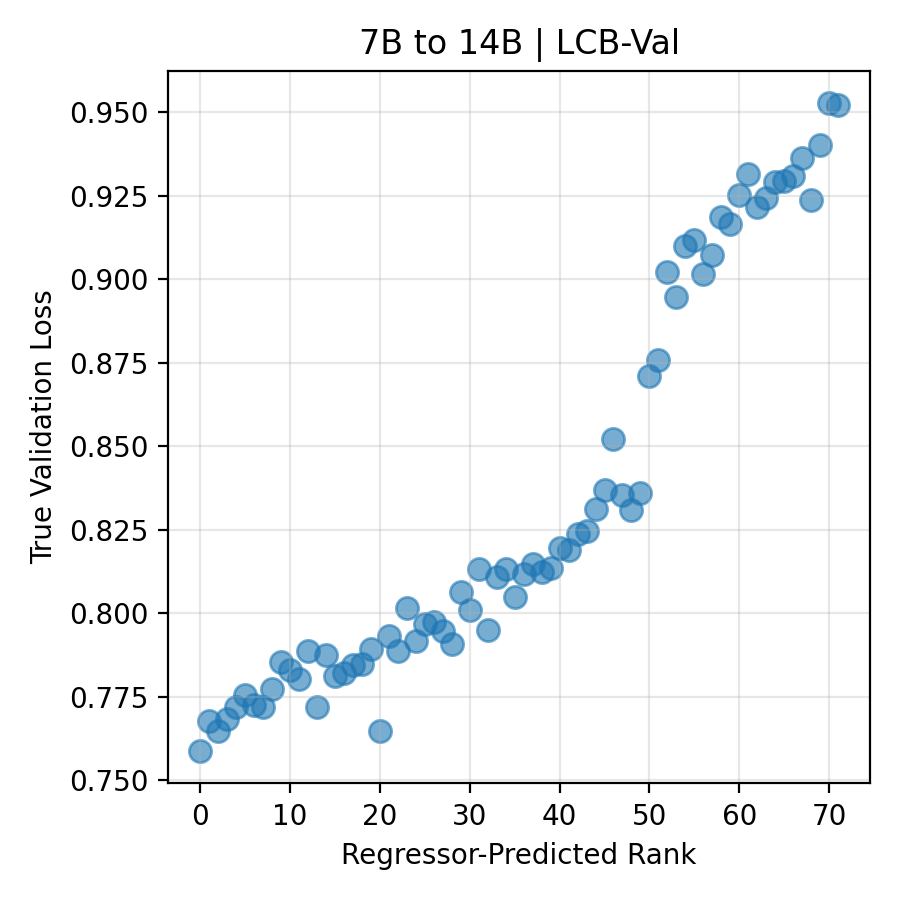}
        \end{subfigure}\hfill
        \begin{subfigure}[b]{0.249\textwidth}
            \includegraphics[width=\textwidth]{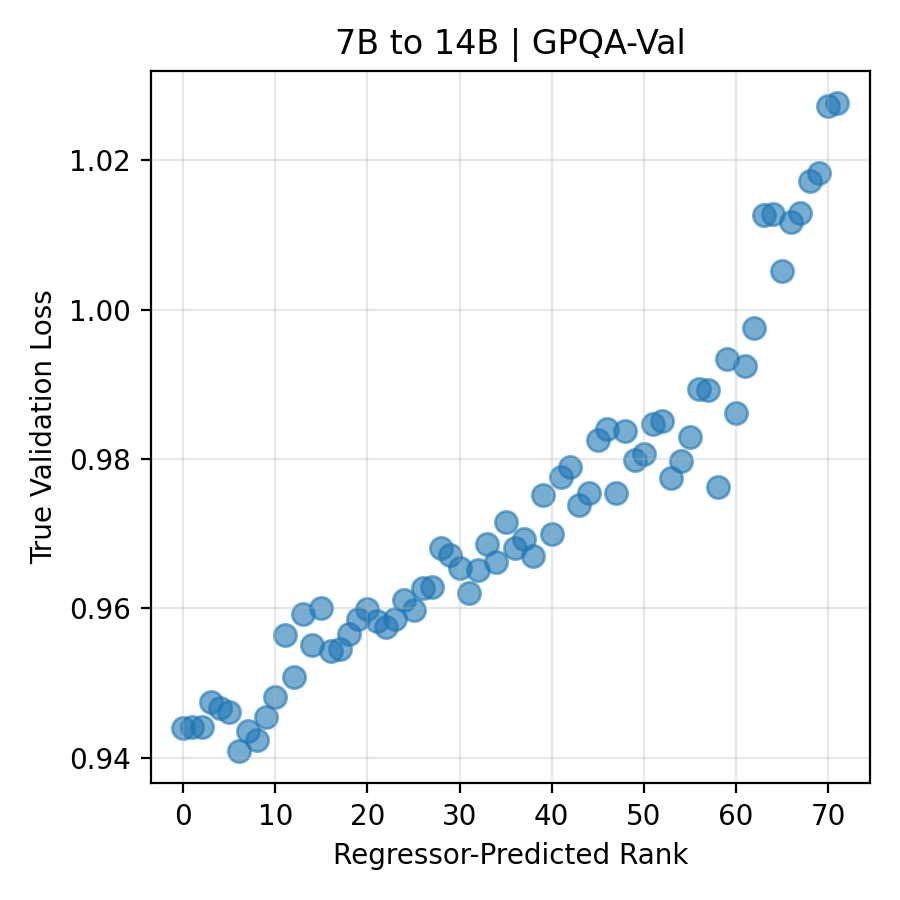}
        \end{subfigure}
        \caption{Generalization of Regressor-Predicted Rank to 2$\times$ Larger Model Size}
        \label{fig:larger-model-rank-inv-hyp}
    \end{subfigure}

    \vspace{0.8em}

    \begin{subfigure}[t]{\textwidth}
        \centering
        \begin{subfigure}[b]{0.249\textwidth}
            \includegraphics[width=\textwidth]{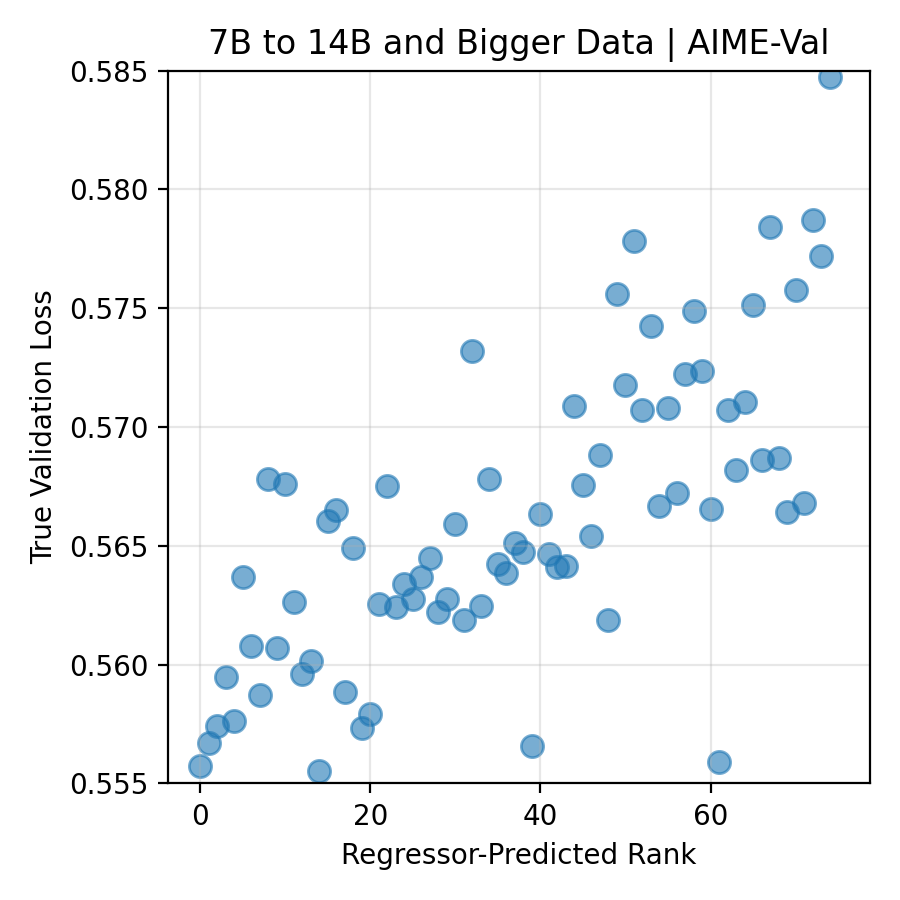}
        \end{subfigure}\hfill
        \begin{subfigure}[b]{0.249\textwidth}
            \includegraphics[width=\textwidth]{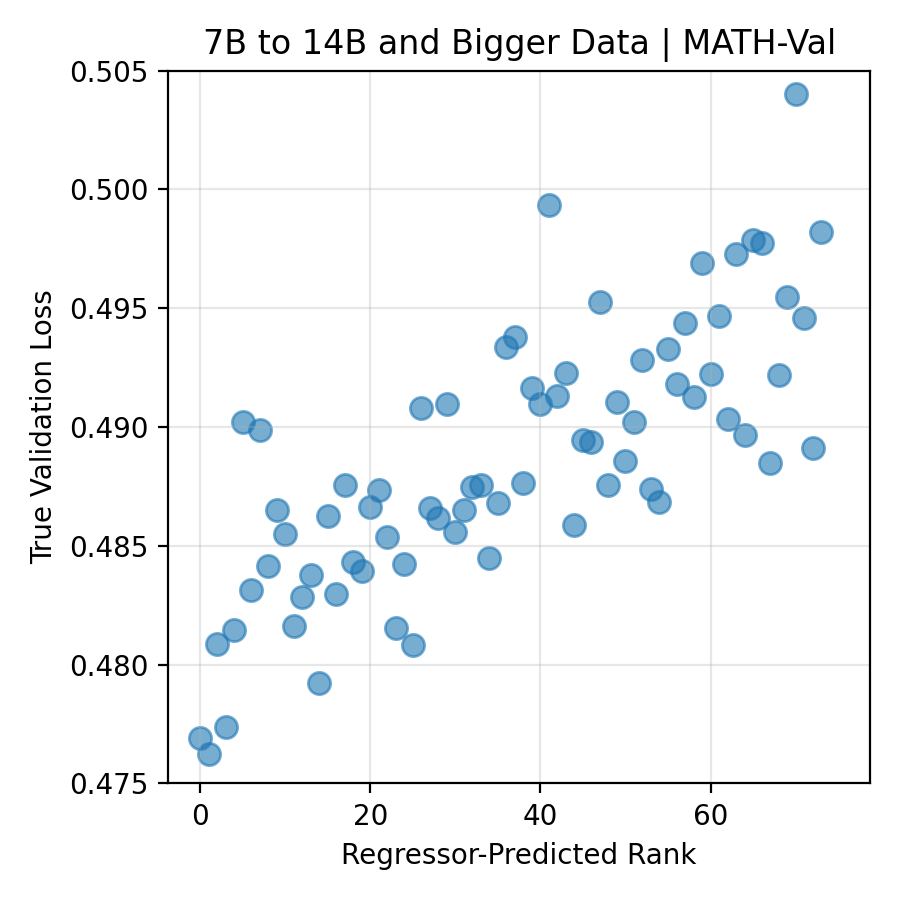}
        \end{subfigure}\hfill
        \begin{subfigure}[b]{0.249\textwidth}
            \includegraphics[width=\textwidth]{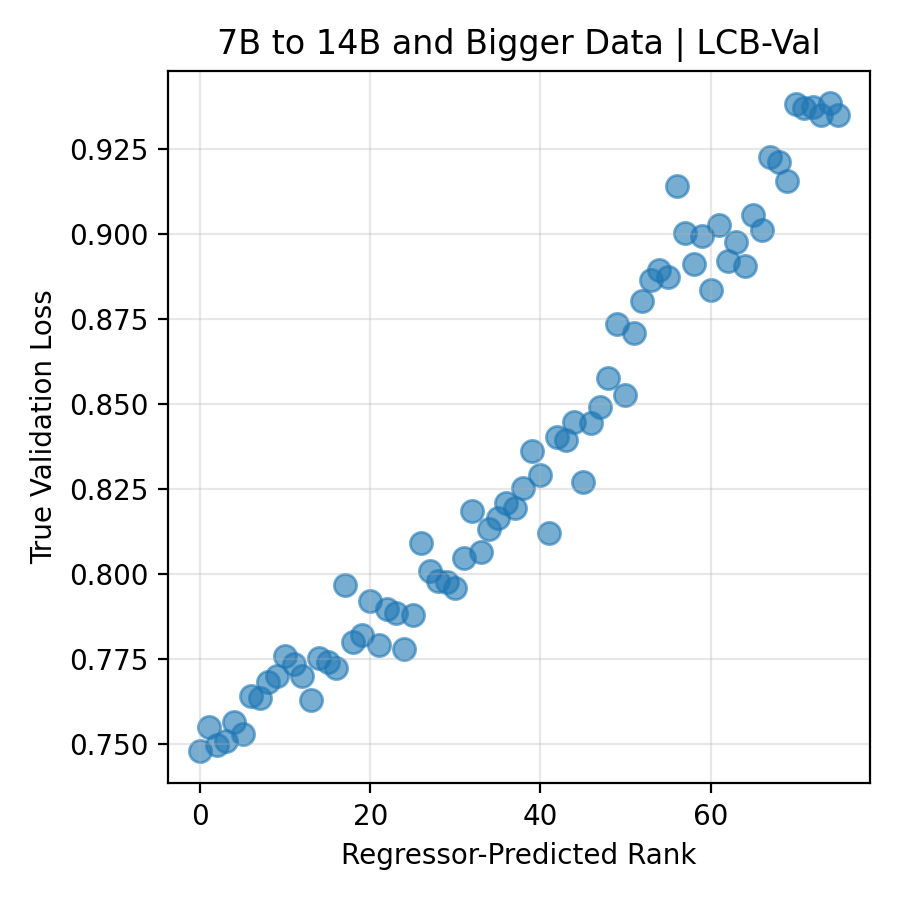}
        \end{subfigure}\hfill
        \begin{subfigure}[b]{0.249\textwidth}
            \includegraphics[width=\textwidth]{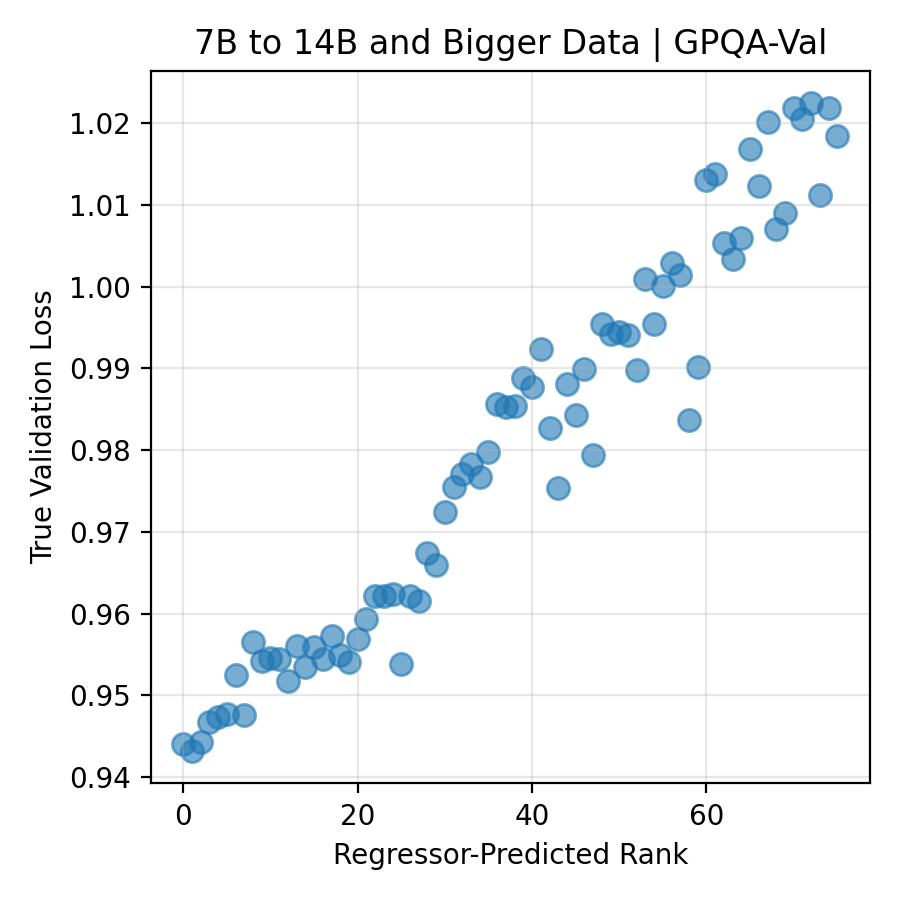}
        \end{subfigure}
        \caption{Generalization of Regressor-Predicted Rank to 2$\times$ Larger Model Size and 2$\times$ Larger Data Size.}
        \label{fig:larger-model-larger-data-rank-inv-hyp}
    \end{subfigure}

    \caption{\textbf{Generalization of regressor-predicted rank across model and data scaling.}  We plot the true validation loss of a larger model, \texttt{Qwen-2.5-14B}, against the regressor-predicted rank, where the regressor was trained using regression data obtained from post-training a smaller model, \texttt{Qwen-2.5-7B}. Validation losses are reported for: AIME-Val, MATH-Val, LCB-Val, and GPQA-Val. We observe an approximately monotonic relationship between the regressor-predicted rank and the post-training validation loss of the larger model.}
    \label{fig:combined-larger-model-rank-inv-hyp}
\end{figure*}

In Figures \ref{fig:larger-model-rank-inv-hyp} and \ref{fig:larger-model-larger-data-rank-inv-hyp}, we test whether regressor-predicted ranking of mixtures continues to track the rank-order of true validation loss when transferred beyond the original proxy setting. Specifically, it evaluates whether the swarm data collected via \texttt{Qwen-2.5-7B} training runs is predictive of validation loss when post-training a larger \texttt{Qwen-2.5-14B} model. The results indicate a generally monotonic relationship between the regressor-predicted rank and true performance. This trend remains visible when we scale both model size and post-training dataset size by $2\times$, although the relationship becomes slightly noisier. Overall, this suggests that the regressor has the ability to judge mixture quality that transfers across both model sizes and data scales.

\begin{table*}[t]
\caption{\textbf{Generalization of Learned Data Mixtures to Larger Model and Data Sizes.} We report \textit{pass@1} on AIME, MATH-500, LCB, and GPQA when the data mixtures are transferred to larger post-training models, namely \texttt{Qwen-2.5-14B} and \texttt{Qwen-2.5-32B}; and to larger data sizes, namely from $20K$ samples to $40K$ samples. We compare our learned mixture against three baselines: \textbf{Manual}, a manually-designed recipe; \textbf{Chameleon}, a heuristic mixture recipe; and \textbf{Random}, the natural empirical distribution of OpenThoughts-3. Bold denotes best non-manual mixture method.}
\label{tab:quantitative-pass-at-1}
\begin{subtable}[t]{\linewidth}
\caption{Generalization to Larger Model Sizes}
\vspace{-1em}
\begin{center}
\begin{tabular}{@{}llcc|ccc@{}}
\toprule
             & &  & \multicolumn{4}{c}{Data Mixture}     \\ \cmidrule(l){4-7} 
             & &      & Manual & Chameleon & Random & Ours \\ \midrule
\multirow{6}{*}{\texttt{Qwen-2.5-14B}} & AIME-2026    &      & 38.96   &  38.75   &  37.08   &  \textbf{43.54}   \\
& AIME-2025    &      & 38.12  &  31.67    &  34.79     &   \textbf{36.04}     \\
& AIME-2024    &      &  41.88  &  42.08  & 41.25     &   \textbf{45.42}   \\
& MATH-500     &      &  91.83  &  \textbf{91.73}   &  91.11         &  91.41       \\
& LCB \texttt{v4\_v5} &  & 37.69   &  32.46     &    31.72      &   \textbf{35.82}     \\
& GPQA-D &      &  53.06 &  \textbf{52.84}    &     50.03     &     52.21    \\ \cmidrule(l){2-7}
\rowcolor{gray!10} \cellcolor{white} & Average ($\uparrow$)  &      &  50.26  &  48.26    &      47.66   &  \textbf{50.74}      \\ \midrule
\multirow{6}{*}{\texttt{Qwen-2.5-32B}} & AIME-2026    &      &  68.54    &   66.67       &   62.92   &  \textbf{67.29}         \\
& AIME-2025    &      &  62.71    &   60.21       &       60.00   &    \textbf{66.88}       \\
& AIME-2024    &      &  68.33    &   64.38       &   66.25     &    \textbf{67.50}       \\
& MATH-500     &      &  96.53    &     \textbf{96.43}     &  96.36        &    96.33       \\
& LCB \texttt{v4\_v5} &  &   54.10   &  \textbf{ 55.60 }      &   55.22       &    55.22       \\
& GPQA-D &      &  62.47    &     63.10     &     \textbf{65.03}        &    63.29       \\\cmidrule(l){2-7}
\rowcolor{gray!10} \cellcolor{white} & Average ($\uparrow$) &      &  68.78  &  67.73  & 67.63 &  \textbf{69.42}  \\ \bottomrule
\end{tabular}
\end{center}
\end{subtable}
\vspace{0.0em}

\begin{subtable}[t]{\linewidth}
\caption{Generalization to Larger Model + Larger Dataset Size}
\vspace{-1em}
\begin{center}
\begin{tabular}{@{}llcc|ccc@{}}
\toprule
             & & & \multicolumn{4}{c}{Data Mixture}     \\ \cmidrule(l){4-7} 
             & &      & Manual & Chameleon & Random & Ours \\ \midrule
\multirow{6}{*}{\texttt{Qwen-2.5-14B}} & AIME-2026    &  &  45.00     &   42.08   &   38.75      &   \textbf{43.33}          \\
& AIME-2025    &  &  37.29     &  37.71    &    33.54    &   \textbf{40.83}      \\
& AIME-2024    &  &  51.04     &  \textbf{50.00}    &  42.08       &  48.75    \\
& MATH-500     &      &  92.86    &   92.46    &   91.90    &   \textbf{92.49}      \\
& LCB \texttt{v4\_v5} &      &  37.69  & 37.31    &  37.69  &   \textbf{44.40}      \\
& GPQA-D &      &    54.26   &  \textbf{53.35}    &  53.00     &   52.21      \\ \cmidrule(l){2-7}
\rowcolor{gray!10} \cellcolor{white} & Average ($\uparrow$)  &      &  53.02  &  52.15    &  49.49    &   \textbf{53.67}     \\ 
\bottomrule
\end{tabular}
\end{center}
\end{subtable}
\end{table*}

\subsubsection{Test Benchmark Performance}

In Table~\ref{tab:quantitative-pass-at-1}, we show the final \texttt{pass@1} performance of our proposed method versus the mixture baselines: Manual, Chameleon, and Random under transfer to larger model and dataset scale settings. For larger-model generalization, our mixture achieves the best average \textit{pass@1} for both \texttt{Qwen-2.5-14B} and \texttt{Qwen-2.5-32B}, showing that mixtures identified from smaller proxy runs remain effective after scaling model size. We also observe strong benchmark-level gains, especially on AIME and competitive performance on LCB, while some baselines remain competitive on MATH-500 and GPQA-D. When increasing both model size and data size---where the data size is doubled from 20,000 samples to 40,000 samples---our mixture achieves the best average performance.

\subsubsection{Importance of Multiple Attributes}
In Table~\ref{tab:attribute_ablation_larger_model} we assess whether there is value in having multiple attributes: domain, difficulty, and CoT length. We can see that having all 3 attributes is beneficial to the predictive performance of the regressor in the generalization setting of $2\times$ larger-model size. Among the single-attribute variants, domain is by far the most informative attribute, while difficulty-only and CoT-length-only mixtures perform substantially worse. This suggests that domain composition captures much of the task signal, but that difficulty and reasoning length provide complementary information that further improves mixture quality when modeled jointly. Overall, these results justify the use of a multi-attribute factorization rather than optimizing over any single attribute in isolation.

\begin{table*}[t]
\centering
\caption{\textbf{Ablation of Factorized Attributes for Larger Model Transfer.} We report the regressor performance (in terms of Spearman rank correlation $\rho$) in predicting the validation losses for the larger model \texttt{Qwen-2.5-14B} when the regressor is given access only to a subset of attributes in the mixture weights. A checkmark indicates that the corresponding attribute is included in the mixture parametrization, while a cross indicates that it is not.}
\label{tab:attribute_ablation_larger_model}
\begin{tabular}{@{}ccc|cccc@{}}
\toprule
Domain & Difficulty & CoT Length & AIME-Val & MATH-Val & LCB-Val & GPQA-Val \\ \midrule
\cmark & \xmark & \xmark & 0.898 & 0.979 & 0.982 & 0.751 \\
\xmark & \cmark & \xmark & 0.293 & 0.379 & 0.413 & 0.558 \\
\xmark & \xmark & \cmark & 0.352 & 0.323 & 0.279 & 0.424 \\
\cmark & \cmark & \cmark & \textbf{0.919} & \textbf{0.981} & \textbf{0.983} & \textbf{0.887} \\ \bottomrule
\end{tabular}
\end{table*}

\section{Conclusion}
In this work, we studied whether data design for reasoning fine-tuning can be framed as a task-conditioned optimization problem over multi-attribute data mixtures. Using OpenThoughts-3 as the source reasoning dataset, we introduced a factorized parametrization over domain, difficulty, and CoT length that keeps the design space tractable without requiring the full combinatorial parametrization. We instantiated this formulation with a proxy-driven pipeline combining Dirichlet exploration, smaller-scale post-training runs, and regression-based mixture search. Across AIME, MATH-500, LiveCodeBench, and GPQA, the resulting learned mixtures improved average downstream accuracy relative to the baselines. We also found that mixture rankings estimated from smaller-model SFT transfer to larger-model and larger-data SFT settings. An important direction for future work is to extend this framework to curriculum design in continual-learning settings, where the optimal reasoning-data mixture can evolve over time. Another promising direction is to study whether the method can infer effective mixtures in regimes where only a small amount of high-quality task-relevant data is available and must be combined with a broader pool of seemingly task-irrelevant reasoning data sources.

\section*{Acknowledgments}
The work was performed under Contract DE-AC52-07NA27344 with the U.S. Department of Energy and supported by the LLNL-LDRD Program under Project Numbers 24-ERD058. The United States Government retains, and the publisher, by accepting the article for publication, acknowledges that the United States Government retains a non-exclusive, paid-up, irrevocable, world-wide license to publish or reproduce the published form of this manuscript, or allow others to do so, for United States Government purposes. (LLNL-CONF-2017738)

\bibliography{colm2026_conference}
\bibliographystyle{colm2026_conference}

\clearpage
\appendix
\section{Training Hyperparameters}
In this section, we provide the training hyperparameters for various fine-tuning.
\begin{table}[h]
\centering
\caption{Training hyperparameters for fine-tuning experiments.}
\label{tab:training_hyperparameters}
\begin{tabular}{@{}lr@{}}
\toprule
\textbf{Hyperparameter} & \textbf{Value} \\
\midrule
Maximum Sequence Length & 16,384 \\
Optimizer & AdamW \\
Learning Rate & $1 \times 10^{-5}$ \\
Weight Decay & $1 \times 10^{-4}$ \\
Adam $\beta_1$ & 0.9 \\
Adam $\beta_2$ & 0.95 \\
Learning Rate Schedule & Cosine \\
Warmup Ratio & 0.05 \\
Training Epochs & 1 \\
Per-Device Batch Size & 1 \\
Gradient Accumulation Steps & 1 \\
Effective Batch Size & 32 \\
Precision & \texttt{bfloat16} \\
Completion-Only Loss & Enabled \\
FSDP Strategy & Full Shard \\
\bottomrule
\end{tabular}
\end{table}

\section{Implementation and Evaluation Framework}

\subsection{Validation for Mixture Optimization}
For mixture optimization, we compute cross-entropy loss on held-out validation sets associated to MATH, GPQA, LiveCodeBench, and AIME as discussed in Table \ref{tab:val-short-hands}. Teacher model solutions are generated using \texttt{QwQ-32B}~\citep{qwq32b}, a strong reasoning model, to produce reference completions for validation problems. These teacher-generated validation sets provide gold-standard reasoning traces for measuring student model quality without accessing test data.

Cross-entropy evaluation pipeline loads fine-tuned student models and computes per-token negative log-likelihood on the teacher completions on the validation datasets. We compute completion-only cross-entropy loss (ignoring prompt tokens) across all validation examples. Lower validation loss is expected to indicate better alignment with the teacher reasoning patterns that are expected to correlate with end performance.

\subsection{Performance on Test Benchmarks}
We perform final evaluation of fine-tuned models (both ours and the baselines) on suite of test benchmarks using LightEval~\citep{lighteval}, an evaluation harness designed for large language models. Our evaluation setup leverages vLLM~\citep{vllm} as the inference backend, configured with tensor parallelism (equal to 4) and data parallelism distributed across multiple compute nodes for efficient batch processing.

We use the LightEval framework for evaluation. All evaluations use the following configuration: models are loaded with a maximum context length of 32768 tokens in \texttt{bfloat16} precision, with GPU memory utilization capped at 60\% for stability. For generating model responses, we employ temperature sampling at $T=0.7$ with nucleus sampling ($p=1.0$), allowing up to 24,576 new tokens per generation---leaving the remaining 8192 tokens for prompt. The evaluation runs on AMD MI250X GPUs using ROCm 6.3.1, with Ray~\citep{ray} coordinating distributed inference across nodes. For all benchmarks, we generate 16 samples per problem to compute \texttt{pass@1}~\citep{codex}.

\subsection{Gradient-Boosted Regressor for Mixture Optimization}

We train a gradient-boosted decision tree (GBDT) regressor on the collected swarm of data mixtures and the resulting performance of the post-trained model on the validation set of interest $\smash{\{(\bw^{(n)}, y^{(n)})\}}$. The aim of the regressor is to predict validation cross-entropy loss from mixing weight vectors on mixing weights not part of the original swarm dataset. The input to the regressor $\bw$ consists of concatenated mixing weights across three mixture dimensions: domain (10 categories: algebra, arithmetic, calculus, chemistry, code\_contest, code\_reasoning, discrete\_math, geometry, physics, probability\_statistics), difficulty (3 levels: low, medium, high), and chain-of-thought length (3 bins: short, medium, long), yielding a 16-dimensional simplex-constrained vector. We use LightGBM~\citep{ke2017lightgbm} for training the gradient-boosted decision trees.

\subsection{Task-Specific Mixture Optimization with Attainability Constraints}

To identify the optimal mixture for a specific task (e.g., MATH, GPQA, or chemistry), we employ a constrained optimization procedure that respects data availability. We first densely sample candidate mixture configurations from the Dirichlet prior, then filter for \emph{attainable} configurations: those where the required sample count for each (domain, difficulty, CoT length) combination does not exceed the available data for those tag combination.

We then apply the trained regressor to predict validation loss for all attainable candidates, sort by predicted loss, and select the top-100 with lowest predicted loss. Rather than selecting a single mixture, we average the mixing weights across these top-100 candidates to produce a robust consensus mixture that balances exploitation of the regressor's best predictions with hedging against prediction uncertainty. This averaged mixture is then used to select training data and fine-tune a model, which is subsequently evaluated on the target task's test set to obtain the performances reported in Table \ref{tab:quantitative-pass-at-1} for our method.

\subsection{Details of Evaluated Mixing Weights}
\label{ax:mixtures}
\subsubsection{Manual}
In Table \ref{tab:manual-mixing-weights}, we provide the data mixture weights for the manual baseline that we evaluate in our experiments.

\begin{table}[ht]
\centering
\caption{Mixing Weights for Manual Baseline}
\label{tab:manual-mixing-weights}
\begin{tabular}{lccc}
\toprule
 & \multicolumn{3}{c}{Domain} \\
\cmidrule(lr){2-4}
Model & Math & Code & Science \\
\midrule
Manual Mixture for AIME-Val & 1 & 0 & 0 \\
Manual Mixture for MATH-Val & 1 & 0  & 0 \\
Manual Mixture for LCB-Val & 0 & 1  & 0 \\
Manual Mixture for GPQA-Val & 0 & 0 & 1 \\
\bottomrule
\end{tabular}
\end{table}

\subsubsection{Random}
For this baseline, we randomly sample the required number of samples from the OpenThoughts-3.

\subsubsection{Chameleon}

\textbf{Extending Chameleon to Multi-Attribute Setting.} We use the official Chameleon~\citep{chameleon} implementation to compute mixture weights over distinct data sources. For our multi-attribute setting, in which each sample has three attributes—\textit{domain}, \textit{difficulty}, and \textit{CoT length}—we extend Chameleon by applying it independently, in the standard manner, to each attribute and then concatenating the resulting mixing weights across attributes.

\textbf{Chameleon Methodology.} Specifically, for samples from each tag, we extract middle-layer hidden states from the \texttt{Qwen-2.5-7B} model and average them across tokens and samples to obtain domain embeddings. 
We then compute the domain affinity matrix $ \in \mathbb{R}^{16 \times 16}$) followed by Kernel Ridge Leverage Scores (KRLS), which serve as data-mixture weights \citep{chameleon}.  We adopt the recommended fine-tuning specific hyperparameters from the original work \citep{chameleon}. Hence, we set $\lambda=10.0$, $\texttt{temperature}=0.2$, and a maximum sequence length of $32,768$.  

\textbf{Dealing with Dataset Constraints.} It is possible that the mixing weights returned by the Chameleon approach may not be feasible under the amount of data samples we have available for each tag combination in OpenThoughts-3. Therefore, we further post-process these weights by searching for the nearest mixture weights (in terms of KL divergence) that are achievable under the data constraints. 

\begin{table}[ht]
\centering
\caption{Mixing Weights by Number of Samples for Chameleon}
\label{tab:chameleon-mixing-weights}
\begin{tabular}{llcc}
\toprule
Group & Subcategory & 20K Samples & 40K Samples \\
\midrule
\multirow{10}{*}{Domain}
& Algebra                 & 0.088 & 0.088 \\
& Arithmetic              & 0.087 & 0.087 \\
& Calculus                & 0.090 & 0.090 \\
& Chemistry               & 0.148 & 0.148 \\
& Code Contest            & 0.113 & 0.113 \\
& Code Reasoning          & 0.104 & 0.104 \\
& Discrete Math           & 0.076 & 0.076 \\
& Geometry                & 0.088 & 0.088 \\
& Physics                 & 0.130 & 0.130 \\
& Probability/Statistics  & 0.076 & 0.076 \\ \midrule
\multirow{3}{*}{Difficulty}
& Low                     & 0.271 & 0.089 \\
& Medium                  & 0.714 & 0.892 \\
& High                    & 0.015 & 0.019 \\ \midrule
\multirow{3}{*}{CoT Length}
& Short                   & 0.035 & 0.014 \\
& Medium                  & 0.459 & 0.405 \\
& Long                    & 0.506 & 0.581 \\
\bottomrule
\end{tabular}
\end{table}

\subsubsection{Ours}

In Tables \ref{tab:ours-mixing-weights-20k} and \ref{tab:ours-mixing-weights-40k}, we provide the optimal mixing weights obtained by searching for the best mixture over the GBM regressors for the respective validation sets for the two training data sizes we evaluate: $20K$ samples and $40K$ samples.

\begin{table}[ht]
\centering
\caption{Mixing Weights for Our GBM-Regressor Optimized Mixtures for Number of Training Samples $N=20K$}
\label{tab:ours-mixing-weights-20k}
\begin{tabular}{llcccc}
\toprule
Group & Subcategory & AIME-Val & GPQA-Val & LCB-Val & MATH-Val \\
\midrule
\multirow{10}{*}{Domain}
& Algebra                 & 0.129    & 4.13e-5  & 0.022 & 0.520 \\
& Arithmetic              & 0.044    & 1.40e-10 & 0.017 & 0.061 \\
& Calculus                & 0.016    & 5.66e-4  & 0.011 & 0.012 \\
& Chemistry               & 0.007    & 0.916    & 0.043 & 0.020 \\
& Code Contest            & 0.013    & 0.028    & 0.380 & 0.013 \\
& Code Reasoning          & 0.007    & 0.002    & 0.475 & 0.002 \\
& Discrete Math           & 0.337    & 1.62e-5  & 0.015 & 0.061 \\
& Geometry                & 0.354    & 1.29e-4  & 0.002 & 0.301 \\
& Physics                 & 0.006    & 0.054    & 0.021 & 0.003 \\
& Probability/Statistics  & 0.086    & 4.04e-5  & 0.014 & 0.007 \\ \midrule
\multirow{3}{*}{Difficulty}
& Low                     & 0.223    & 0.368    & 0.006 & 0.567 \\
& Medium                  & 0.688    & 0.518    & 0.983 & 0.409 \\
& High                    & 0.089    & 0.113    & 0.010 & 0.024 \\ \midrule
\multirow{3}{*}{CoT Length}
& Short                   & 0.007    & 0.410    & 0.038 & 0.021 \\
& Medium                  & 0.111    & 0.335    & 0.336 & 0.734 \\
& Long                    & 0.882    & 0.255    & 0.625 & 0.246 \\
\bottomrule
\end{tabular}
\end{table}

\begin{table}[ht]
\centering
\caption{Mixing Weights for Our GBM-Regressor Optimized Mixtures for Number of Training Samples $N=40K$}
\label{tab:ours-mixing-weights-40k}
\begin{tabular}{llcccc}
\toprule
Group & Subcategory & AIME-Val & GPQA-Val & LCB-Val & MATH-Val \\
\midrule
\multirow{10}{*}{Domain}
& Algebra                 & 0.119    & 0.002    & 0.009 & 0.591 \\
& Arithmetic              & 0.038    & 3.21e-5  & 0.026 & 0.030 \\
& Calculus                & 0.020    & 5.74e-5  & 0.011 & 0.010 \\
& Chemistry               & 0.003    & 0.989    & 0.015 & 0.009 \\
& Code Contest            & 0.012    & 0.004    & 0.448 & 0.016 \\
& Code Reasoning          & 0.004    & 0.001    & 0.471 & 0.002 \\
& Discrete Math           & 0.386    & 0.001    & 0.003 & 0.050 \\
& Geometry                & 0.379    & 0.002    & 3.08e-4 & 0.287 \\
& Physics                 & 0.001    & 6.41e-4  & 0.005 & 8.79e-4 \\
& Probability/Statistics  & 0.037    & 1.65e-4  & 0.010 & 0.004 \\ \midrule
\multirow{3}{*}{Difficulty}
& Low                     & 0.200    & 0.638    & 0.002 & 0.490 \\
& Medium                  & 0.701    & 0.314    & 0.994 & 0.479 \\
& High                    & 0.099    & 0.048    & 0.004 & 0.031 \\ \midrule
\multirow{3}{*}{CoT Length}
& Short                   & 0.004    & 0.558    & 0.016 & 0.019 \\
& Medium                  & 0.060    & 0.333    & 0.128 & 0.551 \\
& Long                    & 0.936    & 0.109    & 0.856 & 0.430 \\
\bottomrule
\end{tabular}
\end{table}

\section{Tagging Methodology}
\label{ax:tagging}

\subsection{Chain-of-Thought Length Tagging}

Chain-of-thought (CoT) length is computed by extracting the reasoning trace between \texttt{<think>} and \texttt{</think>} delimiters in model responses, then tokenizing with the \texttt{QwQ-32B} tokenizer~\citep{qwq32b} (matching that of the teacher model that generated the original OpenThoughts-3 samples) to obtain a token count. This raw count is subsequently binned into three categories: \emph{short} (0--6,000 tokens), \emph{medium} (6,001--12,000 tokens), and \emph{long} (12,001--100,000 tokens).

\subsection{Domain Tagging}

For mathematics problems (as identified by the pre-existing tags in OpenThoughts-3), we seek to produce a more fine-grained intra-math subdomain tags. Since there is no meta-data available in OpenThoughts-3 that would facilitate a more fine-grained tagging, we resort to using an LLM for this. We use an LLM \texttt{Qwen-2.5-32B}~\citep{qwen2.5} as a classifier. The LLM is prompted to classify each problem into one of six fine-grained mathematical categories: algebra (linear algebra, complex numbers, functions, equations, inequalities, polynomials, matrices), geometry (Euclidean and coordinate geometry, trigonometry, geometric vectors), calculus (single and multi-variable calculus, vector calculus), discrete mathematics (combinatorics, graph theory, logic, set theory), arithmetic (basic operations, percentages, elementary number manipulation), or probability and statistics. We use temperature 0.0 for deterministic classification.

Non-mathematics problems receive direct rule-based domain mappings based on their \texttt{source} field, as shown in Table~\ref{tab:source_domain_mappings}.

\begin{table}[h]
\centering
\caption{Rule-based domain mappings for non-mathematics problems.}
\label{tab:source_domain_mappings}
\begin{tabular}{@{}ll@{}}
\toprule
\textbf{Source} & \textbf{Assigned Domain} \\
\midrule
\texttt{nvidia/OpenCodeReasoning} & \texttt{code\_reasoning} \\
\texttt{organic-chemistry-questions} & \texttt{chemistry} \\
\texttt{stackexchange\_codegolf} & \texttt{code\_contest} \\
\texttt{stackexchange-physics} & \texttt{physics} \\
\bottomrule
\end{tabular}
\end{table}

\subsection{Difficulty Tagging}

Difficulty scoring employs a two-stage process: first, an LLM-based evaluator assigns raw difficulty scores on a 0--10 scale; second, these scores are binned into three difficulty levels. The scoring phase relies on prompting an LLM to analyze each problem and output a difficulty score. We compute domain-specific scores by running separate tagging passes with domain-appropriate prompts. The binning stage maps raw scores to three categories---\emph{low} (1--3), \emph{medium} (4--6), \emph{high} (7--10)---using the domain-specific score corresponding to each problem's domain. 

\clearpage
\section{Additional Experimental Results}

\subsection{Existence of Pareto Fronts for Multi-Benchmark Mixture Optimization}

\begin{figure}[h]
    \centering

    \begin{minipage}{0.48\textwidth}
        \centering
        \includegraphics[width=\linewidth]{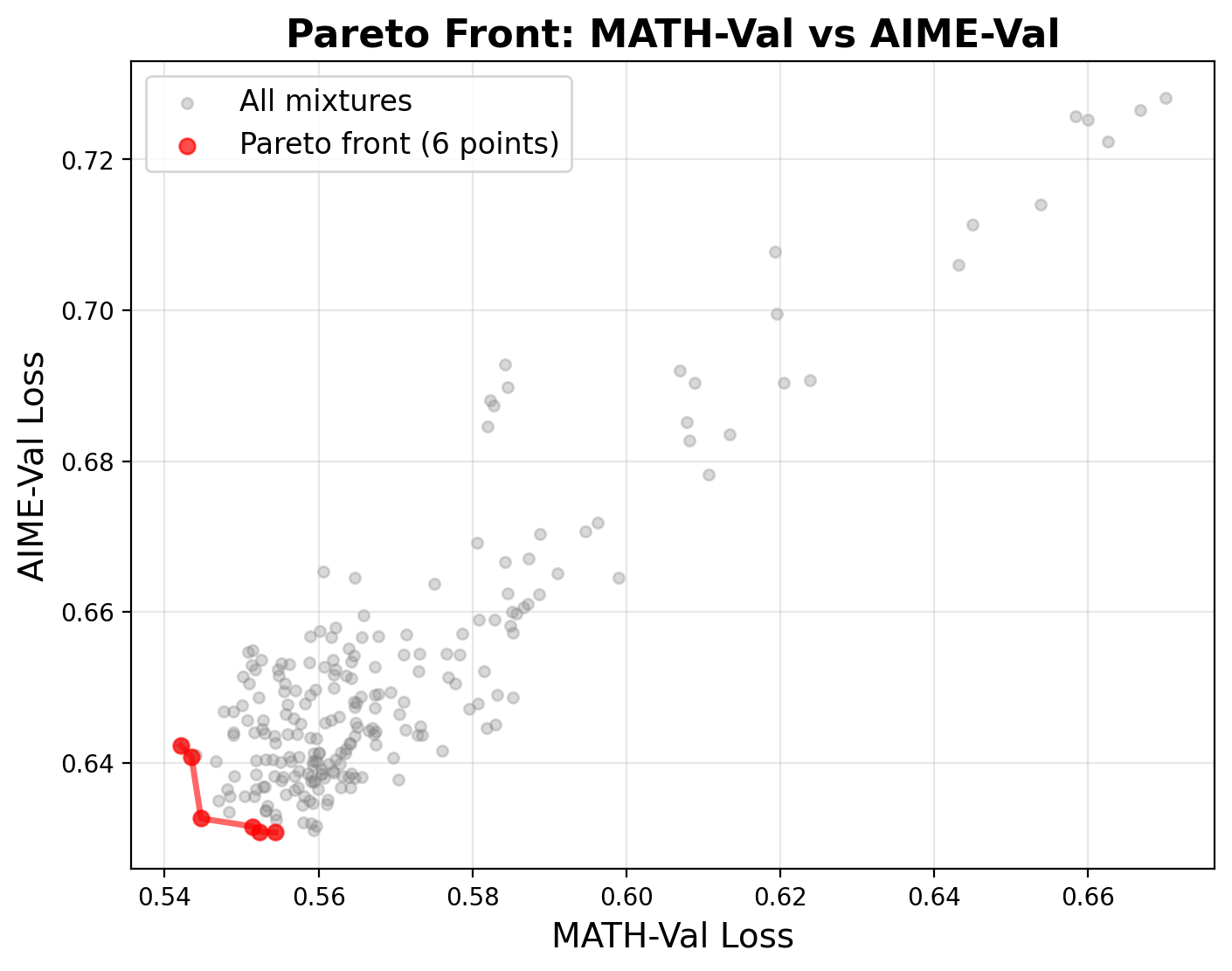}
    \end{minipage}
    \hfill
    \begin{minipage}{0.48\textwidth}
        \centering
        \includegraphics[width=\linewidth]{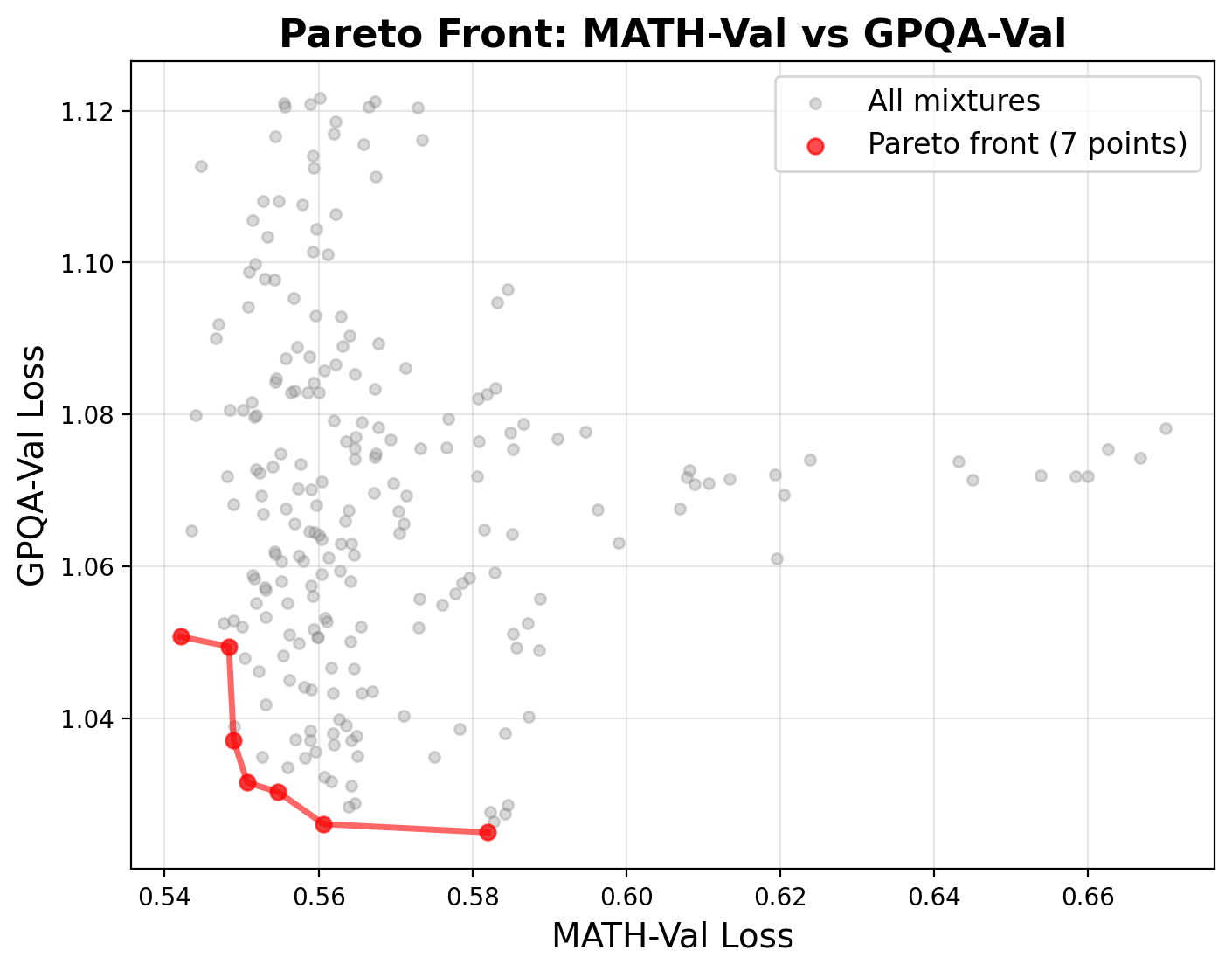}
    \end{minipage}

    \vspace{0.8em}

    \begin{minipage}{0.48\textwidth}
        \centering
        \includegraphics[width=\linewidth]{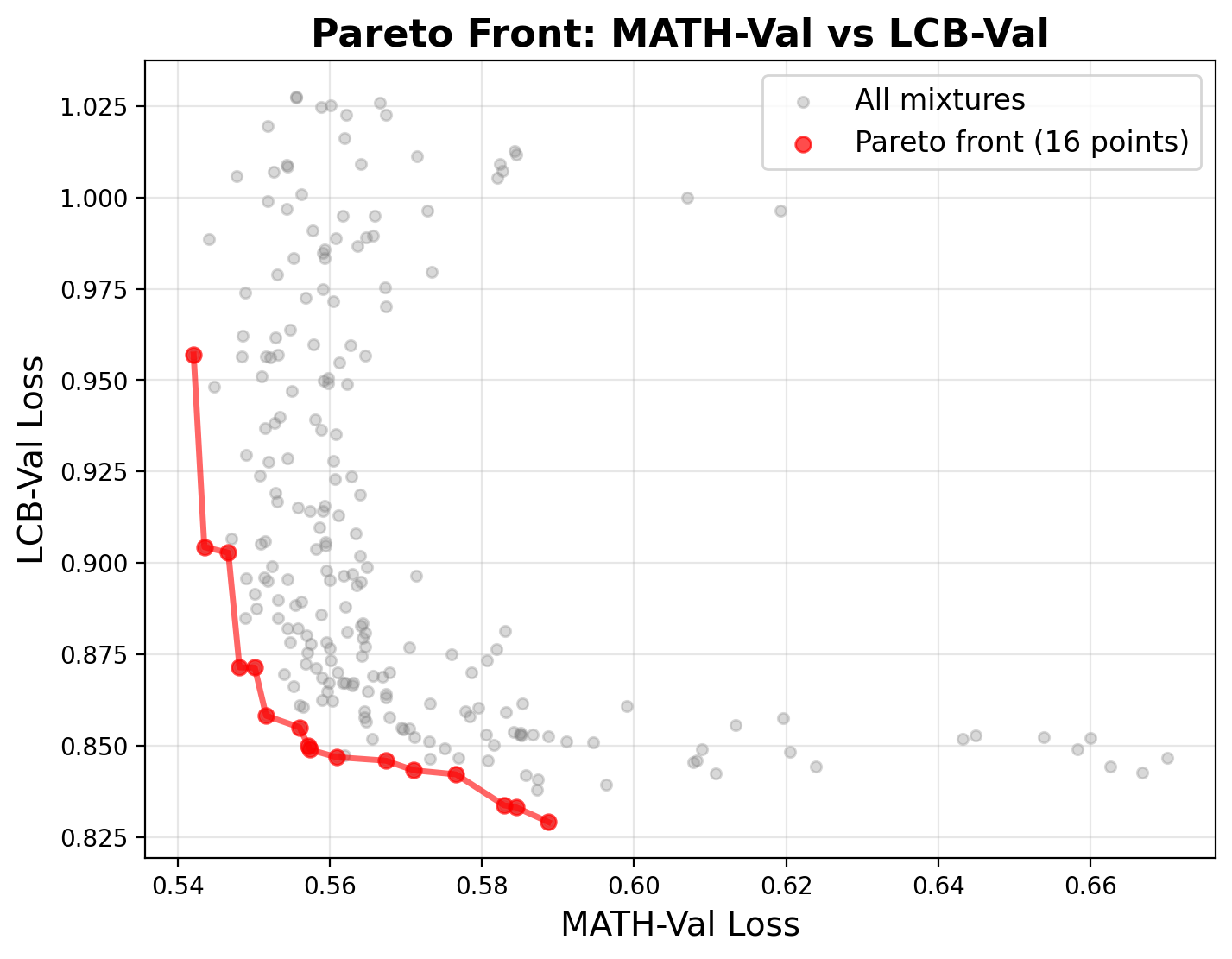}
    \end{minipage}
    \hfill
    \begin{minipage}{0.48\textwidth}
        \centering
        \includegraphics[width=\linewidth]{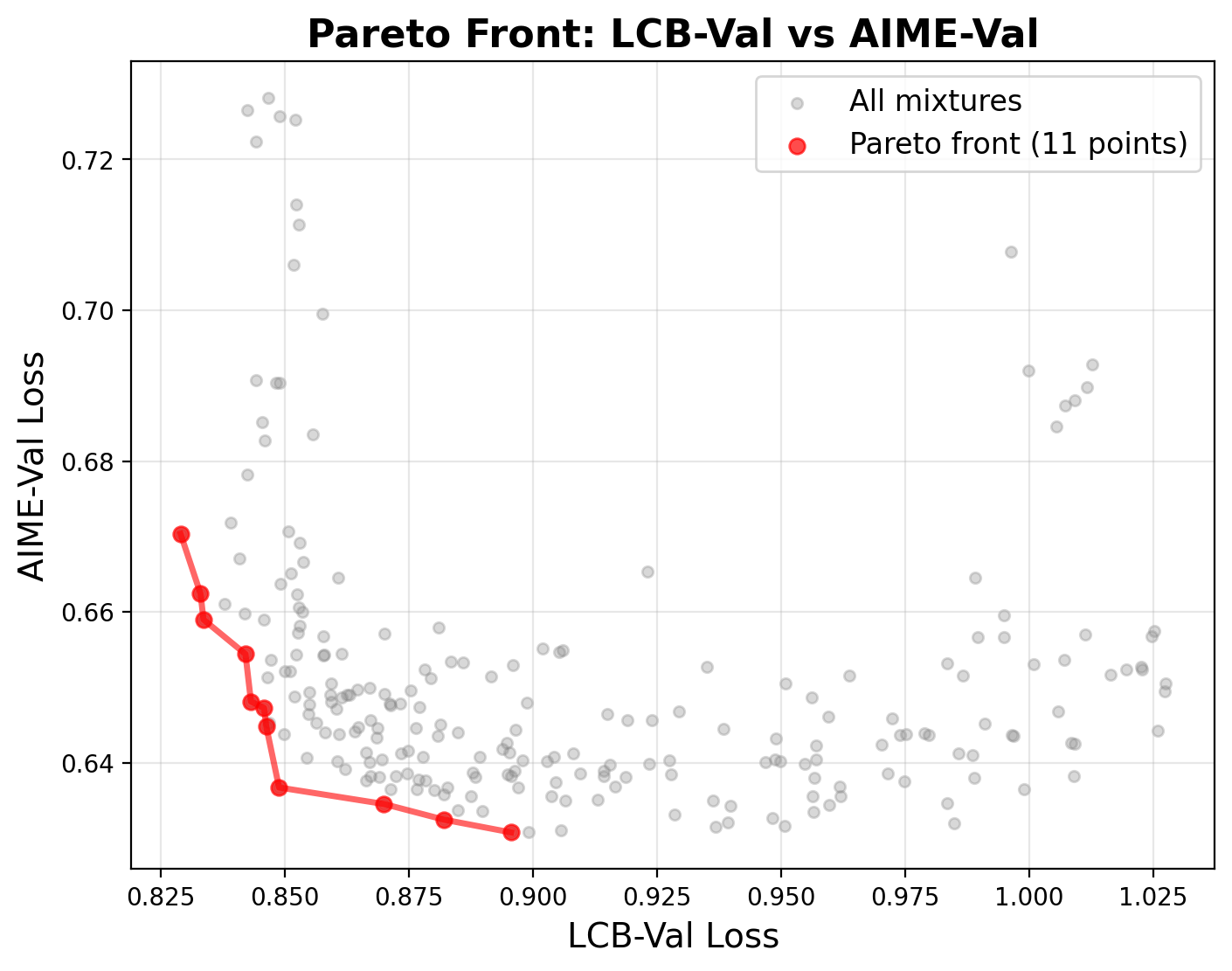}
    \end{minipage}

    \vspace{0.8em}

    \begin{minipage}{0.48\textwidth}
        \centering
        \includegraphics[width=\linewidth]{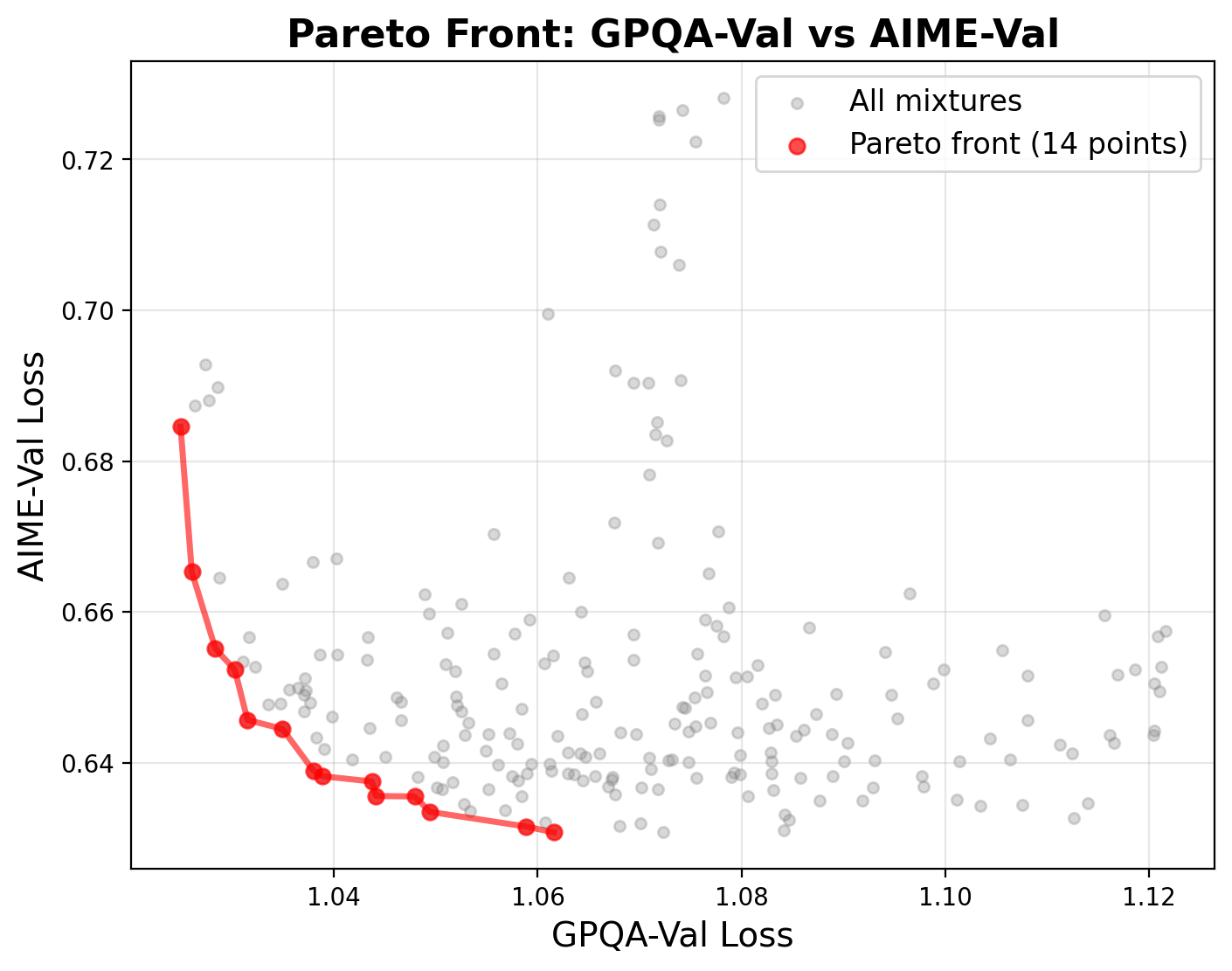}
    \end{minipage}
    \hfill
    \begin{minipage}{0.48\textwidth}
        \centering
        \includegraphics[width=\linewidth]{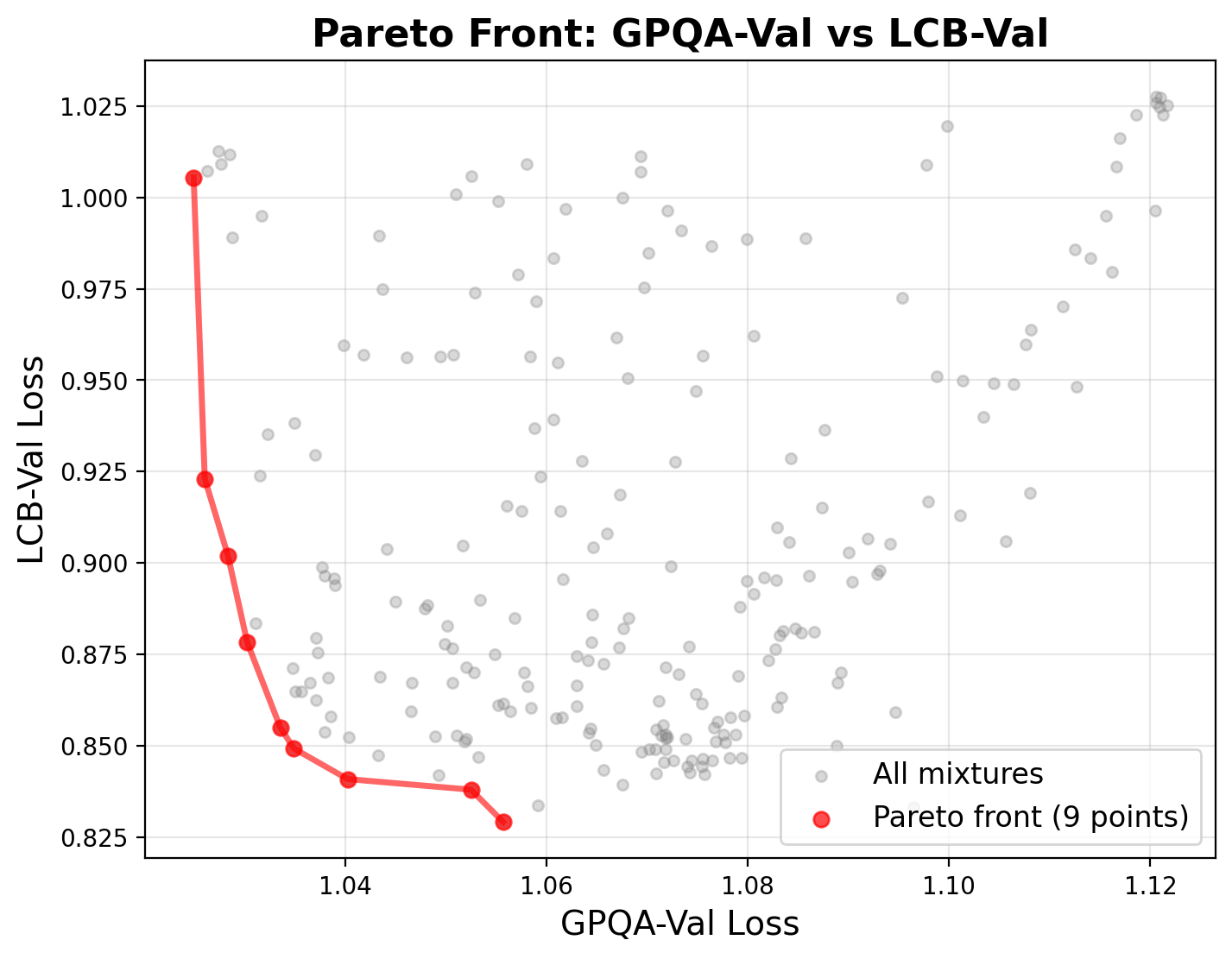}
    \end{minipage}

    \caption{For each pair of benchmarks, we visualize the swarm data points positioned in terms of the measured validation losses on pairs of benchmarks. We can see Pareto fronts that indicate the existence of mixtures that may simultaneously support performance on multiple benchmarks.}
    \label{fig:pareto-2d}
\end{figure}

\end{document}